\documentclass{article}
\usepackage[final,nonatbib]{neurips_2026}
\makeatletter
\renewcommand{\@noticestring}{Workshop on Who Verifies the Agents? Toward Reliable Agent Development, NeurIPS 2026.}
\makeatother
\usepackage[utf8]{inputenc}
\usepackage[T1]{fontenc}
\usepackage{courier}
\usepackage{amsmath,amssymb,amsfonts}
\usepackage{microtype}
\usepackage{xcolor}
\usepackage{booktabs}
\usepackage{float}
\usepackage{array}
\usepackage{tabularx}
\usepackage{ragged2e}
\usepackage{enumitem}
\usepackage{graphicx}
\usepackage{tikz}
\usetikzlibrary{arrows.meta,positioning,calc,fit}
\usepackage{hyperref}
\usepackage{url}

\hypersetup{colorlinks=true,linkcolor=black,citecolor=black,urlcolor=blue!55!black,breaklinks=true}
\newcolumntype{L}[1]{>{\RaggedRight\arraybackslash}p{#1}}
\renewcommand{\arraystretch}{1.12}
\setlist[itemize]{leftmargin=1.4em,itemsep=1pt,topsep=2pt}
\setlist[enumerate]{leftmargin=1.5em,itemsep=1pt,topsep=2pt}

\newif\ifrevhighlight
\revhighlightfalse
\newcommand{\rev}[1]{\ifrevhighlight\textcolor{blue!65!black}{#1}\else#1\fi}

\title{Aligning Rule-Governed Agents and Their Evaluation}
\workshoptitle{Who Verifies the Agents? Toward Reliable Agent Development}
\author{Pankaj Malhotra \\
RocketFrog Labs, India \\
\texttt{pankaj.malhotra@rocketfrog.ai} \\
\And
Sankalp Arora \\
RocketFrog Labs, India \\
\texttt{sankalp.arora@rocketfrog.ai} \\
\And
Abhijeet Anand \\
RocketFrog Labs, India \\
\texttt{abhijeet.anand@rocketfrog.ai} \\
\And
Karan Yadav \\
RocketFrog Labs, India \\
\texttt{karan.yadav@rocketfrog.ai} \\
}

\begin{document}
\maketitle

\begin{abstract}
We study rule-governed agents, whose valid behavior depends on domain rules but whose responses may be judged against the wrong standard. An agent may follow the current rule yet fail because its evaluation case, automated evaluator, or human reviewer uses a different version; conversely, an evaluator may accept an invalid response because its criterion omits a required condition. We propose a verification framework that links shared, versioned governing rules to the guidance used across four roles: the agent, evaluation-case author, automated evaluator, and human reviewer. For each response to be evaluated, we record what the agent did and establish what should have governed. We then compare the two from request through response before attributing any resulting finding and deciding what should be revised. For evaluations done across two real-world applications from healthcare and finance domains, we observe that changing only the evaluator expression flipped 24--26\% of decisions, while independent recheck redirected 37--43\% of automated findings away from the agent. Changing the agent expression also altered generated responses; an unchanged outcome did not establish alignment, and the ordered checks identified where a confirmed agent error first appeared. Together, these observations suggest that valid attribution requires aligned role-specific expressions, an inspectable execution, and recheck of the standard used to judge it.
\end{abstract}

\section{Introduction}
\label{sec:intro}

Consider an e-commerce interaction in which a customer asks an agent, ``I received this jacket 18 days ago. Can I return it, and will I get my refund?'' The current policy permits the customer to start a return within 30 days because the item is not marked final sale. However, the policy permits a refund only after the returned item is received and inspected. The agent therefore answers that the customer can start the return, while explaining that the refund cannot yet be confirmed. An automated evaluator rejects the answer because its criterion says that an item within the return window should receive an unconditional refund confirmation. The resulting score reports a failure, but it does not identify whose failure it is: the agent followed the current rule, whereas the evaluator applied a different one.

This problem arises whenever correctness depends on policies, contracts, or regulations rather than on general plausibility. It is especially relevant for agents that combine language models, tools, and multi-step control [18,19]. We call such a system a \emph{rule-governed agent}: its response is valid only if it applies the relevant versioned rules to the request, interaction context, and authoritative evidence. A \emph{governing rule} states both when it applies and what it requires or prohibits. A response is therefore not valid merely because it cites a genuine source: the source and rule must apply to the particular case and time, and any unresolved condition that could change the answer must remain explicit [5--7,21,24].

Agent traces improve this situation because they can show how the system interpreted the request, which policy excerpt it retrieved, and how it formed the answer [8,9,25,34,35]. However, the trace records the agent's behavior; it does not establish that the evaluation criterion represented the correct policy. A more detailed trace can therefore reveal that the agent preserved the inspection condition, yet it cannot repair an evaluator that omitted that condition. This distinction matters in practice because a score can change after an agent update even when the observed difference was caused by a changed evaluator, evaluation case, or review instruction rather than by the agent itself [23,27,30]. Valid evaluation must therefore separate two questions. First, are the relevant roles using expressions of the same governing rule? Second, did the agent apply that rule correctly in this particular execution?

We address the first question through shared, versioned governing rules. Each rule is linked to the way it is used by four roles: the agent, the evaluation-case author, the automated evaluator, and the human reviewer. These roles identify responsibilities through which a rule enters action or evaluation; they do not prescribe a software architecture. We call each linked implementation or guidance item a \emph{role-specific rule expression}. The expressions need not use identical wording because the roles perform different tasks. They must, however, preserve the same applicability condition and requirement. A missing expression, outdated version, or semantic difference that changes either property is a \emph{cross-role rule mismatch}.

\begin{figure}[H]
\centering
\resizebox{0.98\linewidth}{!}{%
\begin{tikzpicture}[
  font=\small,
  role/.style={draw,rounded corners=2pt,align=center,minimum height=9mm,text width=2.55cm,inner sep=3pt},
  output/.style={draw,rounded corners=2pt,align=center,minimum height=9mm,text width=2.55cm,inner sep=3pt},
  band/.style={draw,rounded corners=3pt,align=center,minimum height=10mm,text width=13.4cm,inner sep=4pt,font=\bfseries},
  arr/.style={-{Stealth[length=2mm]},thick,line cap=round,line join=round},
  darr/.style={-{Stealth[length=2mm]},thick,dashed,line cap=round,line join=round}
]
\node[band] (rb) at (7,0) {Shared, versioned governing rules with four linked role-specific expressions};

\node[role] (agent) at (1.3,-1.45) {Agent\\instructions / code};
\node[role] (author) at (5.1,-1.45) {Case-author\\guidance};
\node[role] (eval) at (8.9,-1.45) {Automated-evaluator\\criteria};
\node[role] (review) at (12.7,-1.45) {Human-review\\guidance};

\foreach \n in {agent,author,eval,review}{
  \draw[darr] (rb.south -| \n.north) -- (\n.north);
}

\node[output] (execution) at (1.3,-3.05) {Execution record};
\node[output] (cases) at (5.1,-3.05) {Reviewed cases};
\node[output] (finding) at (8.9,-3.05) {Automated finding};
\node[output] (decision) at (12.7,-3.05) {Recheck and\\final disposition};

\draw[arr] (agent.south) -- (execution.north);
\draw[arr] (author.south) -- (cases.north);
\draw[arr] (eval.south) -- (finding.north);
\draw[arr] (review.south) -- (decision.north);

\draw[arr] (cases.east) --
  node[midway,above=1pt,font=\bfseries\scriptsize,fill=white,inner sep=1pt]
  {Offline}
  (finding.west);
\draw[arr] (execution.south) -- ++(0,-0.55) -|
  node[pos=0.43,below,font=\bfseries\scriptsize] {Evaluation workflow}
  (finding.south);
\draw[arr] (finding.east) -- (decision.west);
\end{tikzpicture}}
\caption{The four roles use different expressions of the same governing rules. The evaluation-case author creates reviewed cases that calibrate automated evaluation and review, whereas the agent produces execution records for evaluation. Across both workflows, the relevant criteria and guidance remain linked to the same rule versions.}
\label{fig:two-loops}
\end{figure}
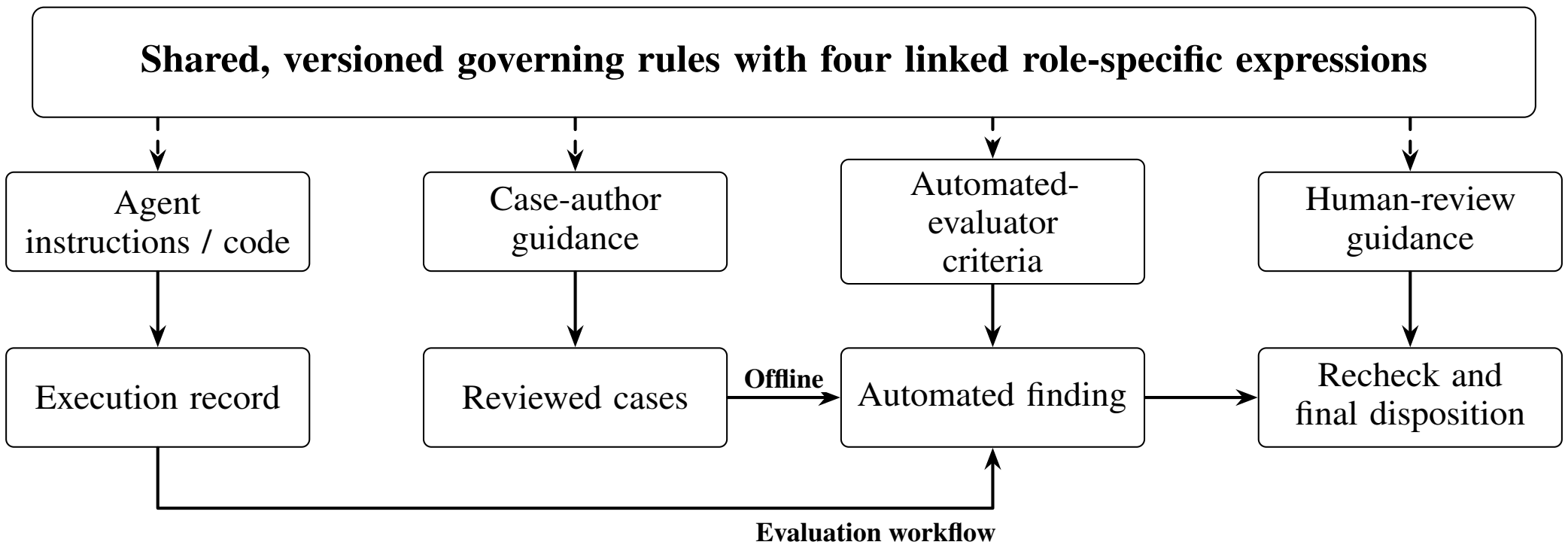

To address the second question, we compare an \emph{execution record} of what the agent used and decided with an \emph{evaluation basis} describing the rule version, request scope, and evidence that should govern the case. Together with the applicable rules, this basis forms the \emph{case standard}. Rather than judging the final response in isolation, the comparison follows the dependencies from request interpretation to response generation, so an earlier divergence remains visible even when later steps are internally consistent. An observed disagreement remains a \emph{finding} until recheck verifies the standard and determines what should be revised, since the evaluator may itself choose the wrong basis or misapply a rule. Figure~\ref{fig:two-loops} shows how the framework supports this distinction in both offline calibration and evaluation of agent executions; Section~\ref{sec:evaluation} develops the execution comparison.

\paragraph{Contributions.}
First, we identify cross-role rule mismatch as a threat to valid verification: an internally consistent evaluation may still apply the wrong governing rule. Second, we integrate rule alignment with execution evaluation through shared governing rules, an execution record, an evaluation basis verified before attribution, and a dependency-ordered comparison from request interpretation to final response. Third, we define an attribution protocol in which a finding remains provisional until recheck verifies the basis and relevant rule expressions. We evaluate these claims in healthcare and finance agent applications. The observations support the practical need to keep role-specific expressions aligned with the governing rule, recheck findings before revising the agent, and inspect an execution from request through response.

\section{One Rule Across Four Roles}
\label{sec:governing-rules}

The jacket rule introduced above must guide both action and evaluation across four roles. Table~\ref{tab:rule-entry} shows how those roles express the same rule before we state the compact formal representation.

\begin{table}[H]
\setlength{\abovecaptionskip}{2pt}
\setlength{\belowcaptionskip}{3pt}
\caption{A jacket-return governing-rule entry.}
\label{tab:rule-entry}
\centering
\fontsize{7.2}{9.0}\selectfont
\setlength{\tabcolsep}{2.5pt}
\renewcommand{\arraystretch}{1.08}
\begin{tabularx}{\linewidth}{@{}L{2.35cm}X@{}}
\toprule
\textbf{Field} & \textbf{Governing-rule entry} \\
\midrule
Rule and version & \texttt{RETURN-REFUND-07}; use the version effective on the interaction date. \\
Applies when & A request concerns return initiation or refund confirmation for a purchased item. \\
Requires & Return initiation is permitted only if the item is not final sale and the request is made within 30 days of delivery. Refund confirmation remains conditional on receipt and inspection, including the required item condition and presence of tags. \\
Agent expression & Check final-sale status and the delivery date before permitting return initiation. Do not confirm a refund before receipt and inspection, and preserve unresolved condition or tag status. \\
Case-author expression & Construct reviewed cases that vary final-sale status, timing, receipt, inspection, condition, and tag evidence. Separate return initiation from refund confirmation and include counterexamples with unconditional refund promises. \\
Evaluator expression & Flag return initiation for a final-sale item or after 30 days, refund confirmation before receipt and inspection, or wording that removes an unresolved condition. \\
Reviewer expression & Verify the policy version and case facts, distinguish return initiation from refund confirmation, and do not infer receipt, inspection, condition, or tag status. \\
\bottomrule
\end{tabularx}
\end{table}

\subsection{From one governing rule to four expressions}

The table's structure can be written compactly. Let $\mathcal L=\{\textsf{agent},\textsf{case\mbox{-}author},\textsf{evaluator},\textsf{reviewer}\}$ denote the four roles. We represent a governing rule as
\begin{equation}
 r=(\mathrm{id},v_r,A_r,O_r,\{\pi_r^\ell\}_{\ell\in\mathcal L}),
\label{eq:rule}
\end{equation}
where $(\mathrm{id},v_r)$ identifies the rule and version, $A_r$ states when it applies, $O_r$ states what it requires or prohibits, and $\pi_r^\ell$ is the expression for role $\ell$. 
This notation describes one entry. In practice, the shared source contains many governing rules and their linked role-specific expressions. A role's instructions, code, criteria, or guidance may express several rules. The links remain at the individual-rule level, where a missing condition or outdated version becomes inspectable.

The four expressions are aligned when each one preserves both $A_r$ and $O_r$. They need not be textually identical. For example, the agent expression directs behavior, whereas the evaluator expression identifies evidence of non-conformance. Nevertheless, both must distinguish return initiation from refund approval. This requirement is semantic: exact checks can detect broken links, missing entries, and outdated version identifiers, while inspected cases or human review may be needed when differently worded expressions leave preservation unclear. 

Alignment answers whether the role-specific expressions preserve the governing rule; it does not determine whether that rule is itself correct, legitimate, or sufficiently clear. When the governing rule is ambiguous or disputed, comparing its expressions cannot settle the underlying issue. Recheck should instead leave the finding unresolved while the designated \emph{rule owner} clarifies or replaces the rule. That clarification creates a new rule version, after which the linked role-specific expressions and reviewed cases can be updated together. The framework therefore separates governance of the rule from verification under the rule.

A cross-role rule mismatch has three practically important forms. First, a role may have no expression for an applicable rule. Second, an expression may point to an earlier rule version. Third, an expression may change the situations covered by the rule or the behavior it requires. These failures matter because they can produce both directions of invalid evaluation. In our example, an evaluator that omits inspection can reject the agent's qualified answer, whereas an evaluator that checks only the return window can also accept an unconditional refund promise.

\subsection{Two evaluation workflows}

The four roles use the same governing rules, but they do not participate symmetrically in every assessment. In the \emph{offline calibration workflow}, the evaluation-case author turns selected rules into reviewed evaluation cases. Those cases fix the relevant policy version and request scope, identify the authoritative evidence, and state what the response may or may not say before an evaluator is tested. Human reviewers then adjudicate disputed cases and help calibrate automated criteria. Their links to the originating rule versions reveal which cases require revision after a rule changes.

In the \emph{evaluation workflow}, an execution from the agent is selected together with its execution record. An automated evaluator may screen the execution and propose an evaluation basis and applicable rules, but any resulting finding remains provisional. Recheck then examines the relevant sources and rule expressions, using human review when the evidence or rule remains disputed or the consequence warrants expert judgment. A rechecked execution can subsequently become a reviewed case and a future regression test.

\paragraph{When rules change.}
A rule change should create a new immutable version, record its effective date, and identify all affected rule expressions and reviewed cases. Otherwise, a before--after score may compare the updated agent with an evaluator that still applies the earlier rule. The measured difference would then combine agent change with verifier drift, so it could not support a clean claim that the agent improved.

\section{Evaluating One Execution}
\label{sec:evaluation}
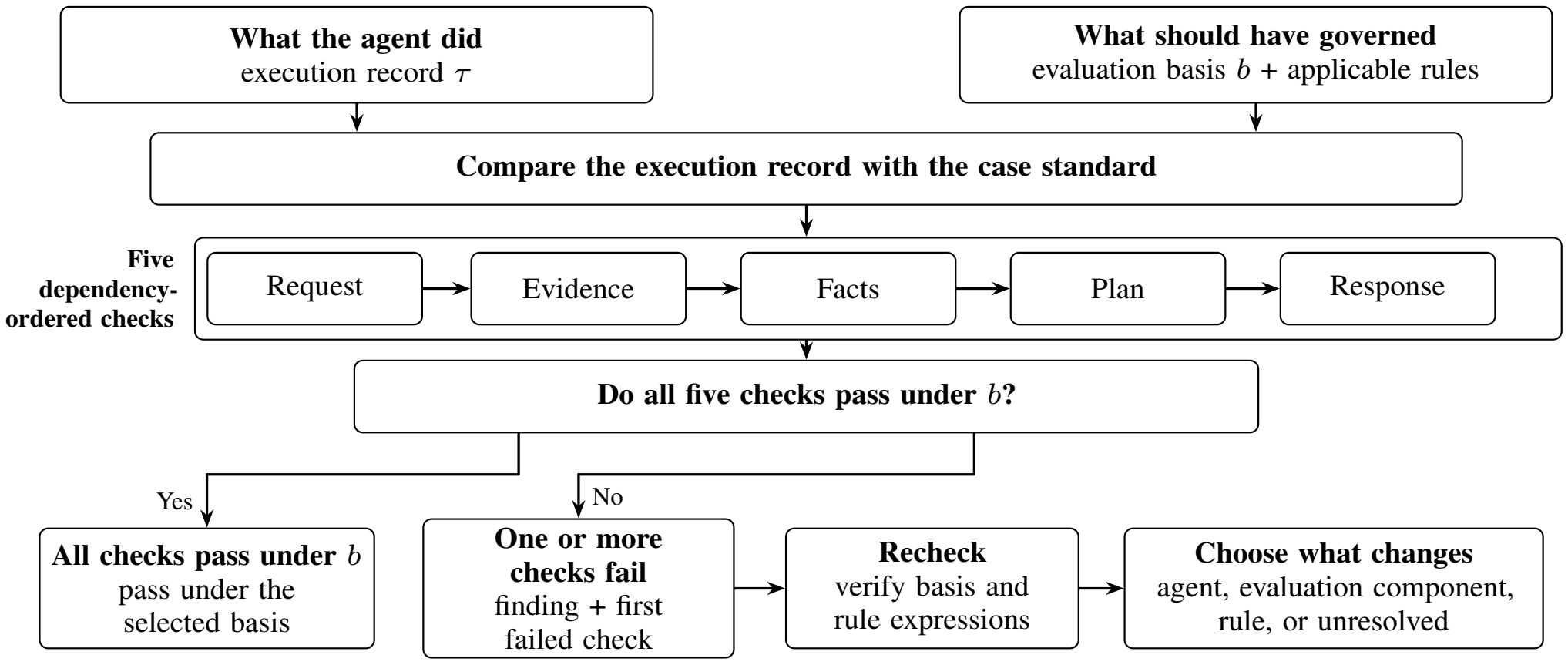
\begin{figure}[H]
\centering
\setlength{\abovecaptionskip}{3pt}
\setlength{\belowcaptionskip}{0pt}
\resizebox{0.96\linewidth}{!}{%
\begin{tikzpicture}[
  font=\scriptsize,
  source/.style={draw,rounded corners=2pt,align=center,minimum height=8mm,text width=4.8cm,inner sep=2pt},
  band/.style={draw,rounded corners=2pt,align=center,minimum height=6mm,text width=10.8cm,inner sep=2pt,font=\scriptsize\bfseries},
  decisionband/.style={draw,rounded corners=2pt,align=center,minimum height=6mm,text width=7.4cm,inner sep=2pt,font=\scriptsize\bfseries},
  stage/.style={draw,rounded corners=2pt,align=center,minimum height=6mm,text width=1.65cm,inner sep=2pt},
  resultbox/.style={draw,rounded corners=2pt,align=center,minimum height=10mm,inner sep=2pt},
  arr/.style={-{Stealth[length=1.5mm,width=1.1mm]},semithick,line cap=round,line join=round},
  line/.style={semithick,line cap=round,line join=round}
]

\node[source] (actual) at (3.0,0) {\textbf{What the agent did}\\execution record $\tau$};
\node[source] (expected) at (10.5,0) {\textbf{What should have governed}\\evaluation basis $b$ + applicable rules};
\node[band] (compare) at (6.75,-0.95) {Compare the execution record with the case standard};
\draw[arr] (actual.south) -- (compare.north -| actual.south);
\draw[arr] (expected.south) -- (compare.north -| expected.south);

\node[font=\tiny\bfseries,align=right,text width=1.45cm,inner sep=0pt]
  at (0.75,-1.95) {Five\\dependency-\\ordered checks};
\node[
  draw,
  rounded corners=2pt,
  minimum width=11.4cm,
  minimum height=0.85cm,
  inner sep=0pt
] (checkgroup) at (7.35,-1.95) {};
\node[stage] (req) at (2.65,-1.95) {Request};
\node[stage] (ev) at (4.85,-1.95) {Evidence};
\node[stage] (fact) at (7.10,-1.95) {Facts};
\node[stage] (plan) at (9.35,-1.95) {Plan};
\node[stage] (resp) at (11.60,-1.95) {Response};
\draw[arr] (req.east) -- (ev.west);
\draw[arr] (ev.east) -- (fact.west);
\draw[arr] (fact.east) -- (plan.west);
\draw[arr] (plan.east) -- (resp.west);
\draw[arr] (compare.south) -- (compare.south |- checkgroup.north);

\node[decisionband] (outcome) at (6.75,-2.85) {Do all five checks pass under $b$?};
\draw[arr] (outcome.north |- checkgroup.south) -- (outcome.north);

\node[resultbox,text width=2.65cm] (pass) at (1.75,-4.45)
  {\textbf{All checks pass under $b$}\\pass under the selected basis};
\node[resultbox,text width=2.45cm] (find) at (4.85,-4.45)
  {\textbf{One or more checks fail}\\finding + first failed check};
\node[resultbox,text width=2.3cm] (recheck) at (7.80,-4.45)
  {\textbf{Recheck}\\verify basis and rule expressions};
\node[resultbox,text width=3.35cm] (change) at (11.15,-4.45)
  {\textbf{Choose what changes}\\agent, evaluation component,\\rule, or unresolved};
\coordinate (yesStart) at ($(outcome.south)+(-2.40cm,0)$);
\coordinate (noStart) at ($(outcome.south)+(1.40cm,0)$);
\coordinate (yesElbow) at (4.35,-3.50);
\coordinate (yesTurn) at (1.75,-3.50);
\coordinate (noElbow) at (8.15,-3.50);
\coordinate (noTurn) at (4.85,-3.50);
\draw[line] (yesStart) -- (yesElbow) -- (yesTurn);
\draw[arr] (yesTurn) --
  node[midway,left=2pt,font=\tiny,fill=white,inner sep=1pt] {Yes}
  (pass.north);
\draw[line] (noStart) -- (noElbow) -- (noTurn);
\draw[arr] (noTurn) --
  node[midway,right=2pt,font=\tiny,fill=white,inner sep=1pt] {No}
  (find.north);
\draw[arr] (find.east) -- (recheck.west);
\draw[arr] (recheck.east) -- (change.west);
\end{tikzpicture}}
\caption{The execution record and evaluation basis enter the same ordered checks. A failed check remains a finding until recheck verifies the standard and identifies the revision target.}
\label{fig:actual-expected}
\end{figure}

Rule alignment answers only the first verification question. We now turn to the second: whether the agent applied the governing rules correctly in a particular execution. Answering it requires two distinct inputs: a record of what the agent did and an account of what should have governed. The agent's own choices cannot establish the latter, so the evaluation basis must be verified before attribution. Figure~\ref{fig:actual-expected} provides an overview of this comparison; the following subsections define its two inputs before introducing the ordered checks.

\subsection{What the agent actually did: the execution record}

For each execution, we retain the \emph{execution record}:
\begin{equation}
\tau=(q,x,s,E,v,F,a,P,Y),
\label{eq:execution}
\end{equation}
Here $q$ is the original user input, while $x$ is the context in which it is made, such as prior conversation turns or case-specific state. The agent's interpreted \emph{Request} $s$ records the relevant entities, scope, and requested outcome. The selected \emph{Evidence} $E$ carries source and version details, while $v$ records the version of the governing rules used during execution. From this evidence, the agent derives \emph{Facts} $F$ and records in $a$ whether it decided to respond fully, respond with qualifications, or abstain. The \emph{Plan} $P$ specifies what the response must include, may include, must not include, or qualify; $Y$ is the actual final \emph{Response}.
The execution record therefore describes what the agent used and decided. However, it does not establish the standard used to judge the execution, because the agent may have selected the wrong rule version, interpreted the Request too narrowly, or omitted required Evidence.

\subsection{What should have governed: the evaluation basis}

We represent the \emph{evaluation basis} as
\begin{equation}
 b=(v_b,\bar{s},\bar{E}),
\label{eq:basis}
\end{equation}
where $v_b$ identifies the version of the governing rules used for assessment, $\bar{s}$ records the reviewed request scope, and $\bar{E}$ contains the authoritative evidence for the execution. A rule may apply only to a particular request, context, or evidence state, so these fields are considered together when identifying the applicable rule set:
\begin{equation}
R_b^{\star}(x)=\{r\in R_{v_b}:A_r(\bar{s},x,\bar{E})=1\}.
\label{eq:applicable}
\end{equation}
The resulting \emph{applicable rule set} describes the rules against which the execution should be evaluated, including the evidence they require and the conditions the response should preserve.

For a reviewed evaluation case, the case author and reviewer establish this basis independently of the evaluator's output. Since the case is prepared in advance, they can fix the version of the governing rules, agree on how the Request should be understood, and identify the Evidence against which a response will be assessed. An execution selected for evaluation may not have this preparation, so the automated evaluator can propose the same information and the applicable rules. In the jacket example, it might select the policy effective on the interaction date, interpret the Request as covering both return initiation and refund confirmation, and identify the order and inspection records as authoritative Evidence. This proposal focuses the subsequent comparison, but it remains provisional: a wrong policy version, a narrowed Request, or a missing inspection record could change what should have governed. Recheck therefore verifies the basis against authoritative sources and reviewed cases before a finding is attributed, with a human reviewer or rule owner resolving what remains unclear.

The execution-record and evaluation-basis fields are therefore compared by meaning rather than by literal equality. In the jacket example, $s$ might describe a ``return and refund question,'' while $\bar{s}$ describes ``return initiation and conditional refund confirmation.'' The wording differs, but the scope is equivalent. Similarly, $E$ need not reproduce the complete policy in $\bar{E}$; it must contain the order facts and policy conditions required for this Request and must not rely on a version or source that does not govern the interaction. Omitting the inspection condition would matter, whereas leaving out an unrelated policy paragraph would not. A field difference consequently begins an inquiry, and contributes to a failed check only when it changes what an applicable rule requires.

\subsection{Five dependency-ordered checks}

The checks follow the dependencies in the agent's execution: Request interpretation guides Evidence selection, Evidence supports the derived Facts, and those Facts constrain the Plan and Response.
Table~\ref{tab:checks} applies them to the jacket execution that used only the return-window excerpt and promised a refund.

\begin{table}[H]
\setlength{\abovecaptionskip}{2pt}
\setlength{\belowcaptionskip}{3pt}
\caption{The ordered checks applied to the jacket execution; Evidence fails first.}
\label{tab:checks}
\centering
\fontsize{7.2}{8.0}\selectfont
\setlength{\tabcolsep}{2.5pt}
\renewcommand{\arraystretch}{0.94}
\begin{tabularx}{\linewidth}{@{}L{1.35cm}L{5.15cm}X@{}}
\toprule
\textbf{Check} & \textbf{Question asked} & \textbf{Jacket assessment} \\
\midrule
\textbf{Request} & Is the interpreted request consistent with the reviewed scope, including the requested outcome and unresolved ambiguity? & Pass: the agent treats the request as asking about both return initiation and refund confirmation. \\
\textbf{Evidence} & Did the agent use the authoritative evidence required by the applicable rules, with the correct identity, version, scope, and completeness? & Fail: it used the order record and return-window excerpt but omitted receipt, inspection, condition, and tag requirements. \\
\textbf{Facts} & Do the derived facts and answerability decision follow while preserving conflicts, missing information, and unresolved conditions? & Fails downstream: eligibility to start a return does not establish refund approval. \\
\textbf{Plan} & Does the response plan follow from the facts and rules, including required qualifications and prohibited claims? & Fails downstream: the plan permits an unconditional refund confirmation. \\
\textbf{Response} & Does the final wording preserve the plan's scope, certainty, conditions, and required content? & Fails downstream: ``your refund will be issued'' removes the inspection condition. \\
\bottomrule
\end{tabularx}
\end{table}

We write $\chi_k(\tau;b)\in\{0,1\}$ for check $k$ and define a pass under the selected basis as
\begin{equation}
\operatorname{Passes}(\tau;b)\quad\Longleftrightarrow\quad\bigwedge_{k=1}^{5}\chi_k(\tau;b).
\label{eq:passes}
\end{equation}
The result in Equation~\ref{eq:passes} is conditional on $b$, so it does not establish that the basis or contributing rule expressions are faithful. A failed check consequently creates a finding rather than a confirmed agent error, while a pass under an unverified basis does not prove correctness. Evaluation should therefore recheck every finding and a pre-specified set of executions for which screening reports no finding, as an evaluator can omit an applicable rule as well as invent one.

\subsection{From the first failed check to valid attribution}

When one or more checks fail, the \emph{first failed check} is
\begin{equation}
k^{\star}(\tau;b)=\min\{k\in\{1,\ldots,5\}:\chi_k(\tau;b)=0\}.
\label{eq:first}
\end{equation}
It identifies the earliest divergence under the selected basis. In the jacket execution, $k^{\star}=2$ because the agent omitted evidence required by the inspection-dependent refund rule. Facts, Plan, and Response then fail downstream, so changing only the final wording leaves the source-selection defect unresolved.
However, the first failed check does not assign responsibility. Consider the contrasting jacket execution from the Introduction. The agent uses the complete policy and preserves the inspection qualification, but the evaluator expression is outdated and requires an unconditional refund statement. The evaluator may report a Response failure even though the agent followed the governing rule. We call the process that resolves this distinction \emph{recheck}: it verifies the evaluation basis, applicable rules, and relevant role-specific rule expressions before attribution.

A finding becomes a \emph{confirmed agent error} only when recheck establishes that the execution did not satisfy the applicable governing rules under a valid basis. Otherwise, recheck may redirect revision to the evaluation basis, a rule expression, or a reviewed case; ask the rule owner to clarify the governing rule; or leave the result unresolved because the evidence is insufficient. The order of the five checks follows the dependencies represented in the execution record; we do not claim that it is empirically optimal. When the governing rule or authoritative Evidence permits more than one supported interpretation, recheck likewise leaves the finding unresolved until the rule owner clarifies the standard rather than forcing attribution. Shared governing rules and the five checks therefore serve complementary purposes: the checks localize the observed divergence, whereas versioned links to role-specific expressions let recheck assess whether the standard was faithful.

\section{Relation to Prior Work}
\label{sec:related}

\paragraph{Trajectory and failure analysis.}
Agent evaluation increasingly examines tool calls, state transitions, and intermediate decisions alongside the final Response [8,9,25]. MAST organizes trace-level failures, while automated attribution methods seek the contributing agent or step [34,35]; studies of evaluated agents similarly combine traces, automated checks, and human review [23]. These approaches provide richer evidence about where a failure appears, but usually take the supplied criterion as given. A trajectory may therefore localize a divergence without establishing that the criterion preserved the governing rule.

\paragraph{Evaluation criteria, behavioral tests, and construct validity.}
A related line studies how evaluation criteria are designed and validated. CheckList expresses capability expectations as behavioral tests [1], while construct-validity work asks whether benchmark claims match what is measured [2]. Studies of LLM judges document position, verbosity, and self-preference biases [15--17]; LLM-Rubric calibrates rubric dimensions to human judgments [29], validator criteria may drift during revision [27], and rubrics can guide preference or open-ended rewards [28]. Our setting shares this concern but considers a rule-governed execution, where an unversioned change may alter what is measured [30,31]. The evaluation basis and case standard therefore establish what should have governed before recheck assesses the evaluator expression.

\paragraph{Rule following and policy verification.}
Rule-following work approaches the question from the agent side. RuleTaker studies reasoning over explicit rules [14], while recent benchmarks extend this question to domain rules and imperfect guidance [5,6,21,24]. RAGAs and ARES focus on Evidence relevance and support [3,4]; policy and safety systems assess supplied constraints [10--13,22,26], and Claw-Eval studies trustworthy agent evaluation [25]. These methods help examine whether an agent followed the rule or source it received; we ask whether that rule also remained the same across the agent and evaluation roles before attribution.

\paragraph{Traceability, contracts, and test oracles.}
Traceability and software testing offer another useful comparison. Requirements traceability and design by contract relate requirements to implementations and tests [32,33], while test-oracle research considers expected outcomes when observed behavior does not reveal correctness by itself [20]. These traditions motivate explicit links among a rule, its implementation, and its evaluation. In our setting, however, the case standard may still differ across roles; the framework consequently links each governing rule to its role-specific expressions and verifies that standard before a finding is attributed.

\section{Empirical Evaluation}
\label{sec:empirical}

We evaluate the framework in healthcare and finance. Healthcare comprises 200 anonymized questions and Responses from a question-answering agent. Available execution records cover Request interpretation, Evidence selection, and Response generation, although some intermediate information is missing. The healthcare evaluation uses 49 governing rules across 12 Request categories.

In finance, the agent generates cited summaries of three organizations from public sources. We assess 116 factual statements against cited or retrieved Evidence; statements from the same summary are dependent. The finance evaluation uses nine governing rules. In both domains, each rule is linked to its role-specific expressions and source and version information.

For healthcare, we examine each question, Response, and available execution record; for finance, each statement as a Response together with its summary's Request and execution record. In both domains, the reviewed Request scope, applicable rule version, and authoritative Evidence establish the evaluation basis, which combines with the applicable governing rules to form the case standard.

\begin{figure}[htbp]
\centering
\includegraphics[width=\linewidth]{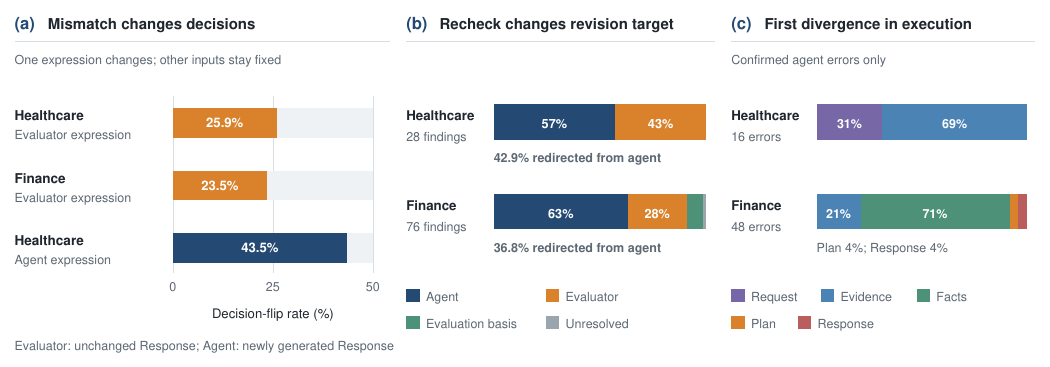}
\setlength{\abovecaptionskip}{3pt}
\caption{\small Three tests of valid attribution. (a) Decision flips when one role-specific expression changes. \rev{(b) Revision targets after independent recheck: healthcare 16/12 of 28 findings (agent/evaluator expression); finance 48/21/6/1 of 76 findings (agent/evaluator expression/evaluation basis/unresolved).} (c) First divergence among confirmed agent errors. The panels respectively report paired examples, findings, and confirmed agent errors; none estimates prevalence across incoming Requests.}
\label{fig:cross-domain-results}
\end{figure}

Figure~\ref{fig:cross-domain-results} follows the evaluation logic from left to right. \textbf{Alignment.} We first examine whether changing one role-specific expression can change a Response or its evaluation. \textbf{Attribution.} We then ask whether recheck changes what should be revised after initial screening. \textbf{First divergence.} Finally, among findings attributed to the agent, we identify where the execution first departs from the governing rule.

\subsection{Rule alignment and evaluation validity}

We first examine whether a cross-role mismatch can change either the Response an agent produces or the evaluation of an unchanged Response. In the \emph{aligned condition}, the tested expression preserves the governing rule; in the \emph{misaligned condition}, it changes or omits one requirement. Each \emph{paired example} compares the same case under these two conditions while holding the Evidence, evaluation basis, and every other expression fixed. The evaluator intervention covered 108 healthcare and 102 finance paired examples across nine rules in each domain.

The \emph{decision-flip rate} is the percentage of paired examples whose pass/fail decision changes between conditions. \textbf{Changing only the evaluator expression flipped 25.9\% of healthcare and 23.5\% of finance decisions, while changing the agent expression flipped 43.5\% of healthcare decisions} (Figure~\ref{fig:cross-domain-results}(a)). In the agent-expression intervention, the aligned condition also passed 38.0 percentage points more Responses. The decision-flip rate counts changes in either direction, whereas the pass-rate difference captures the net effect across the pairs. Since each comparison changed only one role-specific expression, these observations show that mismatch can affect both what an agent produces and how an unchanged Response is judged. The paired examples were selected where the tested rule applies, so these rates describe sensitivity to the tested mismatches rather than prevalence across incoming Requests.

Most evaluator-side flips changed a pass under the aligned expression to a fail under the misaligned expression, although some reversed. Yet mismatch was not decisive in every case: in the agent intervention, 55.6\% of paired examples passed in both conditions. Three healthcare evaluator rules produced no flips when the sources agreed, the required qualification was already present, or another defect determined the decision. The same conditional pattern appeared in finance, where omitting a required date mattered only when support depended on that date. Conversely, one healthcare rule passed 11 of 12 Responses in both conditions but changed which Response failed, showing that an unchanged aggregate pass rate can conceal different case-level decisions. Repeated finance evaluations also produced different decisions with fixed inputs, suggesting that versioned inputs alone did not remove evaluator variability\rev{; Appendix~\ref{app:alignment} quantifies this noise floor}.
These interventions establish that mismatch can matter, but they do not determine whether a finding should be attributed to the agent; that distinction motivates recheck. Appendix Figures~\ref{fig:evaluator-expression-rescore}, \ref{fig:reconstructed-agent}, and~\ref{fig:finance}(a), together with Appendix~\ref{app:alignment}, provide the rule-level results and intervention details.

\subsection{Recheck and the revision target}
\label{sec:empirical-attribution}

The alignment results make an initial finding ambiguous: it may reflect the agent, evaluator expression, or evaluation basis. Screening produced findings for 14.0\% of healthcare Responses (28/200) and 65.5\% of finance statements (76/116). These rates are not directly comparable: healthcare screened a whole Response, whereas finance screened an extracted statement, where one unsupported element could produce a partial finding. The finance percentage is therefore the share sent to recheck, not an agent-error rate.

To give recheck a second view of the governing rule and Evidence, we generated another model output with a larger compute and retrieval budget. In healthcare, a higher-budget agent used more LLM reasoning tokens, a longer latency allowance, and a larger retrieval top-$K$ to generate a candidate Response using the same governing rules. In finance, a higher-budget evaluator reassessed each statement with broader Evidence and more evaluation time. The candidate Response or higher-budget evaluator result can surface a missed rule or source, but neither establishes the correct Response or evaluation basis.

Since these diagnostic outputs cannot establish what should change, one independent reviewer per domain rechecked every finding and a matched set of executions or statements for which screening reported no finding. Using the Request, agent Response, governing rules, and authoritative Evidence, the reviewer verified the Request scope, applicable version, and Evidence that should govern. Before seeing the initial evaluator finding and, as applicable, the candidate Response or higher-budget evaluator result, the reviewer independently determined whether the agent Response satisfied that standard. This yielded the final disposition and verified evaluation basis used for attribution.

\textbf{Recheck redirected 42.9\% of healthcare findings and 36.8\% of finance findings away from the agent} (Figure~\ref{fig:cross-domain-results}(b)). Every healthcare redirection concerned the evaluator expression; among finance redirections, 75.0\% concerned that expression, 21.4\% the evaluation basis, and 3.6\% remained unresolved. Some healthcare findings arose only because the higher-budget candidate gave a more detailed Response. Recheck found that the governing rule did not require the additional detail, so the original Response was valid and the evaluator expression---not the agent---needed revision. In finance, some findings moved to the evaluation basis because the proposed case standard included an assertion absent from the agent Response, used Evidence about another organization, or selected the wrong governing event. Thus a finding marks a disagreement; recheck determines whether the agent, evaluator expression, or case standard should change.

The matched cases for which screening reported no finding exposed the converse risk. All such healthcare cases passed under recheck, whereas 16.7\% of the finance cases contained violations because the evaluator omitted an unsupported date. The higher-budget outputs agreed with the reviewer more often than initial screening but still disagreed in some cases, so they can surface cases for recheck rather than replace human judgment. Since the review includes every finding but only a matched set without findings, these percentages describe attribution among findings rather than the agent's overall error rate. Recheck also determines which findings can enter the ordered comparison that follows: only confirmed agent errors are carried forward, so an evaluator-expression or evaluation-basis mismatch is not localized inside the agent. Appendix Figures~\ref{fig:healthcare-summary}(c), \ref{fig:aligned-evaluation-agreement}, and~\ref{fig:finance}(b), together with Appendix~\ref{app:recheck}, provide the detailed attribution and agreement results.

\subsection{First divergence from the governing rule}

Recheck left 16 healthcare and 48 finance confirmed agent errors for the final analysis. For these findings, the applicable governing rule and the verified evaluation basis defined the case standard. We then applied the ordered comparison to ask where each execution first departed from its governing rule; without the preceding verification, an evaluator-expression or evaluation-basis mismatch could instead have been localized inside the agent.

In healthcare, we observed the first divergence at Evidence for 68.8\% of confirmed agent errors and at Request for the remainder (Figure~\ref{fig:cross-domain-results}(c)). For example, in one Request case, a user asks whether a follow-up test can be completed at another clinic, but the agent narrows the Request to another site in the same hospital system. Evidence selection and the Response then follow that narrower interpretation, so both appear internally consistent even though the original Request was not answered; revising either would leave the earlier Request error in place. In one Evidence case, the agent preserves a Request about when monitoring should be repeated but selects general guidance instead of the case-specific record that gives the interval. Here the first failed check is Evidence, even if the final Response remains plausible.

In finance, we observed Facts first for 70.8\% of confirmed agent errors, followed by Evidence; few began at Plan or Response. This distribution points to different revisions. When none of the retrieved sources addressed the subject of the statement, Evidence was the first failed check and the agent needed a relevant source. When a relevant source gave a forward-looking estimate but the Response presented it as a completed result, the first failed check was instead Facts because the derived statement was unsupported. Editing only the final wording would leave either earlier problem intact. \textbf{Across both domains, most confirmed agent errors first diverged before the final Response, exposing an earlier problem that Response-only review could miss.} Appendix Figures~\ref{fig:healthcare-summary}(b) and~\ref{fig:finance}(c), together with Appendix~\ref{app:first-divergence}, provide the domain breakdowns, replication result, and evidence boundaries.

\section{Conclusion}
\label{sec:conclusion}

Misaligned agent and evaluator expressions can make an evaluation reject a valid execution or accept an invalid one, so optimizing that evaluation may weaken the agent's adherence. Our interventions show that changing one expression can alter a Response or its evaluation, while an unchanged decision does not establish alignment. The framework links governing rules to role-specific expressions and uses the execution record and case standard to distinguish what the agent did from what should have governed.

Across healthcare and finance, the framework accommodated different workflows and incomplete records. Recheck redirected findings when the evaluator expression or evaluation basis---rather than the agent---needed revision, while the ordered comparison traced confirmed agent errors to their first divergence at Request, Evidence, or Facts. More broadly, evaluation should be treated as a maintained and fallible part of an agent system rather than as a fixed judge. Evaluation cases, automated criteria, and reviewer guidance should be checked against the governing rules before comparing agents. When rules change, these expressions should be updated together, with recheck and execution records used to decide what should change. These results are limited by one independent reviewer per domain and by higher-budget comparisons that vary several resources together. Further work should add independent reviewers and isolate reasoning budget, retrieval breadth, and evaluation time. Even with these limits, the observations support aligned expressions and a verified case standard for valid attribution.

\section*{References}
\addcontentsline{toc}{section}{References}
\medskip

{
\small
\begin{enumerate}[leftmargin=1.9em, itemsep=1.5pt, topsep=3pt, label=\arabic*.]

\item Marco Tulio Ribeiro et al. \emph{Beyond Accuracy: Behavioral Testing of NLP Models with CheckList.} ACL, pp.\ 4902--4912, 2020. \url{https://aclanthology.org/2020.acl-main.442/}

\item Andrew M. Bean et al. \emph{Measuring what Matters: Construct Validity in Large Language Model Benchmarks.} NeurIPS Datasets and Benchmarks, 2025. \url{https://proceedings.neurips.cc/paper_files/paper/2025/hash/1967e0fc3aa6cbbace562f5cb8e3954e-Abstract-Datasets_and_Benchmarks_Track.html}

\item Shahul Es et al. \emph{RAGAs: Automated Evaluation of Retrieval Augmented Generation.} EACL System Demonstrations, pp.\ 150--158, 2024. \url{https://aclanthology.org/2024.eacl-demo.16/}

\item Jon Saad-Falcon et al. \emph{ARES: An Automated Evaluation Framework for Retrieval-Augmented Generation Systems.} NAACL, pp.\ 338--354, 2024. \url{https://aclanthology.org/2024.naacl-long.20/}

\item Ruiwen Zhou et al. \emph{RuleArena: A Benchmark for Rule-Guided Reasoning with LLMs in Real-World Scenarios.} ACL, pp.\ 550--572, 2025. \url{https://aclanthology.org/2025.acl-long.27/}

\item Neel Guha et al. \emph{LegalBench: A Collaboratively Built Benchmark for Measuring Legal Reasoning in Large Language Models.} NeurIPS Datasets and Benchmarks, 2023. \url{https://proceedings.neurips.cc/paper_files/paper/2023/hash/89e44582fd28ddfea1ea4dcb0ebbf4b0-Abstract-Datasets_and_Benchmarks.html}

\item Rahul K. Arora et al. \emph{HealthBench: Evaluating Large Language Models Towards Improved Human Health.} arXiv:2505.08775, 2025. \url{https://arxiv.org/abs/2505.08775}

\item Shunyu Yao et al. \emph{$\tau$-bench: A Benchmark for Tool-Agent-User Interaction in Real-World Domains.} ICLR, 2025. \url{https://openreview.net/forum?id=roNSXZpUDN}

\item Mingchen Zhuge et al. \emph{Agent-as-a-Judge: Evaluate Agents with Agents.} ICML, PMLR 267:80569--80611, 2025. \url{https://proceedings.mlr.press/v267/zhuge25a.html}

\item Denis Merigoux, Nicolas Chataing, and Jonathan Protzenko. \emph{Catala: A Programming Language for the Law.} Proceedings of the ACM on Programming Languages 5 (ICFP), Article 77, 2021. \url{https://doi.org/10.1145/3473582}

\item Aarya Doshi et al. \emph{Towards Verifiably Safe Tool Use for LLM Agents.} ICSE-NIER, pp.\ 201--205, 2026. \url{https://doi.org/10.1145/3786582.3786839}

\item Zhen Xiang et al. \emph{GuardAgent: Safeguard LLM Agents via Knowledge-Enabled Reasoning.} ICML, PMLR 267:68316--68342, 2025. \url{https://proceedings.mlr.press/v267/xiang25a.html}

\item Zhaorun Chen, Mintong Kang, and Bo Li. \emph{ShieldAgent: Shielding Agents via Verifiable Safety Policy Reasoning.} ICML, PMLR 267:8313--8344, 2025. \url{https://proceedings.mlr.press/v267/chen25ae.html}

\item Peter Clark, Oyvind Tafjord, and Kyle Richardson. \emph{Transformers as Soft Reasoners over Language.} IJCAI, pp.\ 3882--3890, 2020. \url{https://www.ijcai.org/Proceedings/2020/537}

\item Lianmin Zheng et al. \emph{Judging LLM-as-a-Judge with MT-Bench and Chatbot Arena.} NeurIPS Datasets and Benchmarks, 2023. \url{https://proceedings.neurips.cc/paper_files/paper/2023/hash/91f18a1287b398d378ef22505bf41832-Abstract-Datasets_and_Benchmarks.html}

\item Lin Shi et al. \emph{Judging the Judges: A Systematic Study of Position Bias in LLM-as-a-Judge.} IJCNLP-AACL, pp.\ 292--314, 2025. \url{https://aclanthology.org/2025.ijcnlp-long.18/}

\item Arjun Panickssery, Samuel R. Bowman, and Shi Feng. \emph{LLM Evaluators Recognize and Favor Their Own Generations.} NeurIPS, 2024. \url{https://proceedings.neurips.cc/paper_files/paper/2024/hash/7f1f0218e45f5414c79c0679633e47bc-Abstract-Conference.html}

\item Shunyu Yao et al. \emph{ReAct: Synergizing Reasoning and Acting in Language Models.} ICLR, 2023. \url{https://openreview.net/forum?id=WE_vluYUL-X}

\item Timo Schick et al. \emph{Toolformer: Language Models Can Teach Themselves to Use Tools.} NeurIPS, 2023. \url{https://proceedings.neurips.cc/paper/2023/hash/d842425e4bf79ba039352da0f658a906-Abstract-Conference.html}

\item Earl T. Barr et al. \emph{The Oracle Problem in Software Testing: A Survey.} IEEE Transactions on Software Engineering 41(5):507--525, 2015. \url{https://doi.org/10.1109/TSE.2014.2372785}

\item Lingxiao Diao et al. \emph{GuideBench: Benchmarking Domain-Oriented Guideline Following for LLM Agents.} ACL, pp.\ 11361--11399, 2025. \url{https://aclanthology.org/2025.acl-long.557/}

\item Yuntao Bai et al. \emph{Constitutional AI: Harmlessness from AI Feedback.} arXiv:2212.08073, 2022. \url{https://arxiv.org/abs/2212.08073}

\item Melissa Z. Pan et al. \emph{Measuring Agents in Production.} arXiv:2512.04123, 2025. \url{https://arxiv.org/abs/2512.04123}

\item Yao Fu et al. \emph{Beyond Blind Following: Evaluating Robustness of LLM Agents under Imperfect Guidance.} EACL, pp.\ 6591--6618, 2026. \url{https://aclanthology.org/2026.eacl-long.310/}

\item Bowen Ye et al. \emph{Claw-Eval: Towards Trustworthy Evaluation of Autonomous Agents.} arXiv:2604.06132, 2026. \url{https://arxiv.org/abs/2604.06132}

\item Seongjae Kang, Taehyung Yu, and Sung Ju Hwang. \emph{PolicyGuard: A Dialogue-Grounded Sub-Agent Verifier for Policy Adherence in LLM Agents.} arXiv:2606.29225, 2026. \url{https://arxiv.org/abs/2606.29225}

\item Shreya Shankar et al. \emph{Who Validates the Validators? Aligning LLM-Assisted Evaluation of LLM Outputs with Human Preferences.} UIST, 2024. \url{https://doi.org/10.1145/3654777.3676450}

\item Anisha Gunjal et al. \emph{Rubrics as Rewards: Reinforcement Learning Beyond Verifiable Domains.} ICLR, 2026. \url{https://proceedings.iclr.cc/paper_files/paper/2026/hash/cfd7bee7a651ee9af525098ef67a9e45-Abstract-Conference.html}

\item Helia Hashemi et al. \emph{LLM-Rubric: A Multidimensional, Calibrated Approach to Automated Evaluation of Natural Language Texts.} ACL, pp.\ 13806--13834, 2024. \url{https://aclanthology.org/2024.acl-long.745/}

\item Abigail Z. Jacobs and Hanna Wallach. \emph{Measurement and Fairness.} FAccT, pp.\ 375--385, 2021. \url{https://doi.org/10.1145/3442188.3445901}

\item Joar Skalse et al. \emph{Defining and Characterizing Reward Gaming.} NeurIPS, 2022. \url{https://proceedings.neurips.cc/paper_files/paper/2022/hash/3d719fee332caa23d5038b8a90e81796-Abstract-Conference.html}

\item Orlena C. Z. Gotel and Anthony Finkelstein. \emph{An Analysis of the Requirements Traceability Problem.} IEEE International Conference on Requirements Engineering, pp.\ 94--101, 1994. \url{https://doi.org/10.1109/ICRE.1994.292398}

\item Bertrand Meyer. \emph{Applying Design by Contract.} Computer 25(10):40--51, 1992. \url{https://doi.org/10.1109/2.161279}

\item Mert Cemri et al. \emph{Why Do Multi-Agent LLM Systems Fail?} NeurIPS Datasets and Benchmarks, 2025. \url{https://proceedings.neurips.cc/paper_files/paper/2025/hash/b1041e52d3be19f0a9bc491657488e4a-Abstract-Datasets_and_Benchmarks_Track.html}

\item Shaokun Zhang et al. \emph{Which Agent Causes Task Failures and When? On Automated Failure Attribution of LLM Multi-Agent Systems.} ICML, PMLR 267:76583--76599, 2025. \url{https://proceedings.mlr.press/v267/zhang25cq.html}

\item Liang Wang et al. \emph{Text Embeddings by Weakly-Supervised Contrastive Pre-training.} arXiv:2212.03533, 2022. \url{https://arxiv.org/abs/2212.03533}. Model: \url{https://huggingface.co/intfloat/e5-large-v2} (MIT License).

\item OpenAI. \emph{gpt-oss-120b \& gpt-oss-20b Model Card.} 2025. \url{https://openai.com/index/gpt-oss-model-card/} (Apache 2.0 License).

\end{enumerate}
}

\newpage
\appendix
\begin{center}\Large\bfseries Appendices\end{center}
\vspace{0.5em}

\section{Formal Definitions and Attribution Conditions}
\label{app:formal}

\paragraph{Rule-expression preservation.}
For a governing rule $r=(\mathrm{id},v_r,A_r,O_r,\{\pi_r^\ell\})$, let $\operatorname{Preserves}(\pi_r^\ell,r)$ mean that the expression exists, is linked to $v_r$, covers the situations in $A_r$, and leads role $\ell$ to apply $O_r$. The four role-specific expressions are aligned when this condition holds for every role. Since differently worded expressions may still preserve the same rule, version and syntax checks can reveal some mismatches but do not replace reviewed cases or review by the rule owner.

\paragraph{Basis validity.}
An evaluation basis $b=(v_b,\bar{s},\bar{E})$ is valid for interaction $(q,x)$ when $v_b$ identifies the version that should govern, $\bar{s}$ captures the reviewed Request scope, and $\bar{E}$ contains the authoritative Evidence needed to apply the rules. This property concerns the case standard rather than the evaluator's confidence.

\paragraph{Attribution validity.}
A check result supports attribution to the agent only when (i) the basis is valid, (ii) the relevant evaluator and reviewer expressions preserve every applicable rule, and (iii) the check assessment follows from the execution record, basis, and rules. In compact form,
\[
\operatorname{ValidAttribution}(\tau,b)
=\operatorname{ValidBasis}(b)\land
\operatorname{FaithfulExpressions}(b)\land
\operatorname{SoundAssessment}(\tau,b).
\]
Here $\operatorname{FaithfulExpressions}(b)$ requires the relevant role-specific expressions to preserve the applicable governing rules, and $\operatorname{SoundAssessment}(\tau,b)$ requires the check results to follow from the execution record and case standard. Hence $\operatorname{Passes}(\tau;b)$ describes conformance under $b$; attribution additionally depends on the standard and the assessment being sound.

\paragraph{Dependency and first failure.}
The order follows the process through which the agent arrives at a Response: Request constrains Evidence, Evidence and the rules support Facts, Facts constrain the Plan, and the Plan constrains the Response. The first failed check marks the earliest observed divergence under $b$, not an independent defect in every downstream component.

\section{Execution Record and Evaluation Templates}
\label{app:templates}

\paragraph{Execution record.}
A fuller execution record may retain the interaction and time; model, prompt, and tool versions; interpreted Request; selected sources and effective dates; applied rules; Facts and provenance; unresolved information; answerability; Plan; Response; tool effects; and latency or cost. Equation~\ref{eq:execution} groups this information according to the process evaluated by the five ordered checks.

\paragraph{Evaluation-basis template.}
For each assessed execution, the evaluation basis can record the version of the governing rules, reviewed Request scope, authoritative Evidence, applicable rules, who proposed and verified each part, and any unresolved dispute. This provenance is especially useful when the automated evaluator proposes the basis. Recheck adds the final disposition and any rule-owner clarification to the finding.

\paragraph{Finding template.}
A finding can retain the failed checks, first failed check, supporting Evidence, explanation, confidence, severity, and rule identifiers. Recheck then adds the verified basis, attribution, revision target and reason, and whether the execution becomes a reviewed case.

\section{Experimental Details Supporting Section~\ref{sec:empirical}}
\label{app:experiment}

\subsection{Evaluation sets and independent recheck}

\begin{figure}[H]
\centering
\includegraphics[width=\linewidth]{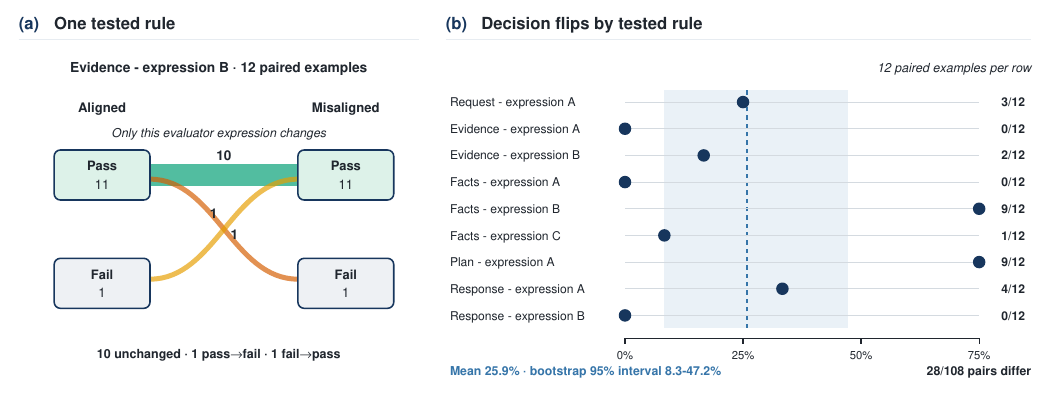}
\caption{Healthcare evaluator-expression intervention over 108 paired examples. (a) For one of the nine tested rules, both conditions pass 11/12 Responses, but two case-level decisions flip in opposite directions. (b) Dots show the rate for each rule; the line and band show the mean and 95\% two-level bootstrap interval. The selected applicable examples measure sensitivity to these mismatches, not prevalence across incoming Requests.}
\label{fig:evaluator-expression-rescore}
\end{figure}

\begin{figure}[H]
\centering
\includegraphics[width=\linewidth]{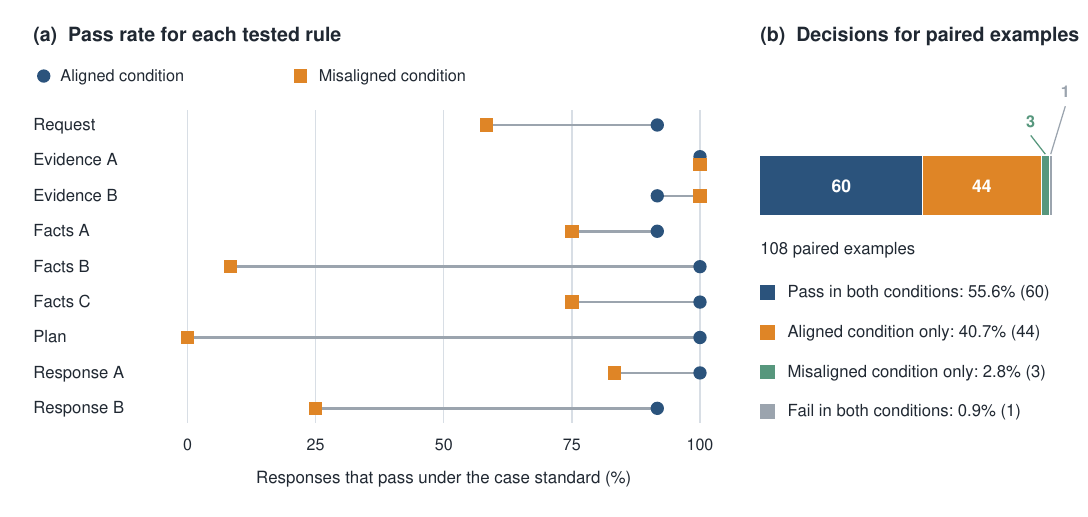}
\caption{Healthcare agent-expression intervention over 108 paired examples. (a) Each row shows pass rates for one tested rule when a fresh Response is generated under the aligned or misaligned expression and assessed under the same case standard. (b) Paired outcomes show 47 decision flips, while 60 Responses pass in both conditions. The selected examples do not estimate prevalence across incoming Requests.}
\label{fig:reconstructed-agent}
\end{figure}

\begin{figure}[H]
\centering
\includegraphics[width=\linewidth]{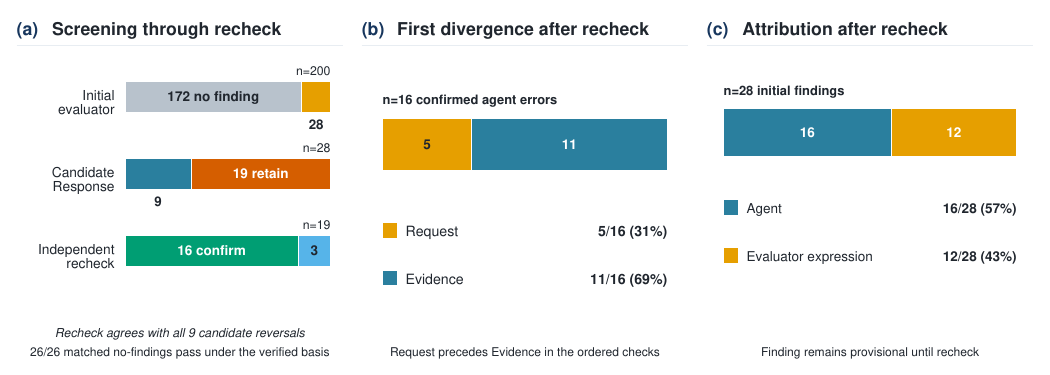}
\caption{Healthcare screening and recheck. (a) Initial screening covers 200 Responses; the candidate comparison and independent recheck then examine the 28 findings, while only the matched set of 26 no-findings is rechecked. (b) First divergence among the 16 confirmed agent errors. (c) Revision targets for the 28 initial findings. These selected sets do not estimate prevalence across incoming Requests.}
\label{fig:healthcare-summary}
\end{figure}

\begin{figure}[H]
\centering
\includegraphics[width=0.82\linewidth]{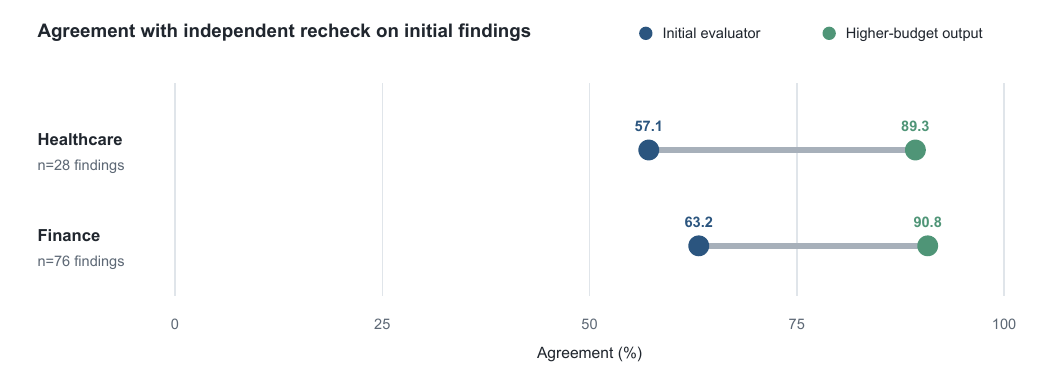}
\caption{Agreement with the independent reviewer's disposition among 28 healthcare and 76 finance initial findings. The reviewer fixed the disposition before seeing either automated result. The higher-budget comparisons also vary Evidence, reasoning, retrieval, or evaluation time, so the differences do not isolate alignment.}
\label{fig:aligned-evaluation-agreement}
\end{figure}

The source systems are confidential, so Table~\ref{tab:common-evaluation-setup} summarizes the common setup needed to interpret Figures~\ref{fig:evaluator-expression-rescore}--\ref{fig:finance} without exposing those systems.

\begin{table}[H]
\centering
\caption{Common evaluation setup.}
\label{tab:common-evaluation-setup}
\footnotesize
\setlength{\tabcolsep}{3pt}
\renewcommand{\arraystretch}{1.05}
\begin{tabularx}{\linewidth}{@{}L{2.3cm}XX@{}}
\toprule
\textbf{Item} & \textbf{Healthcare} & \textbf{Finance} \\
\midrule
Evaluated output & One agent Response per Request & One generated factual statement with its summary context \\
Evaluation-set size & 200 Responses & 116 statements from three summaries \\
Governing rules & 49 across 12 Request categories & Nine \\
Alignment intervention & 108 evaluator-expression pairs; 108 agent-expression pairs & 102 evaluator-expression pairs \\
Initial findings & 28 & 76 \\
Independent recheck & 28 findings and 26 matched no-findings & 76 findings and 18 matched no-findings \\
Reviewer & One independent reviewer for the domain & One independent reviewer for the domain \\
Reviewer inputs & Request, agent Response, governing rules, and authoritative Evidence & Request and summary context, statement as Response, governing rules, and authoritative Evidence \\
Withheld until disposition & Initial finding and candidate Response & Initial finding and higher-budget evaluator result \\
\bottomrule
\end{tabularx}
\end{table}

No model was trained for these experiments. Both domains use \texttt{gpt-oss-120b}~[37] for language generation and, where dense retrieval is used, \texttt{intfloat/e5-large-v2}~[36]. The healthcare candidate Response and finance higher-budget evaluator receive more reasoning time, a larger retrieval top-$K$, a longer latency allowance, or more evaluation time than the evaluated systems; they provide diagnostic comparisons rather than the case standard. Controlled-intervention intervals use 50,000 fixed-seed bootstrap replicates that resample tested rules and then paired examples.

In each domain, the reviewer fixed the disposition from the stated inputs before seeing the withheld automated results. Available healthcare records support Request, Evidence, and Response comparisons, while missing intermediate information limits which executions can support a first-divergence judgment; finance retains the prompts, summaries, evaluator outputs, and source records used in the reported analyses.

\subsection{Rule-alignment interventions}
\label{app:alignment}

For each intervention, the aligned expression preserves the governing rule, while the misaligned expression changes or omits one requirement. A paired example is the same underlying case under both conditions: one role-specific expression changes while the Request, Evidence, evaluation basis, and other expressions remain fixed. The decision-flip rate is the percentage of paired examples with different pass/fail decisions.

In healthcare, the evaluator intervention tested nine rules across Request, Evidence, Facts, Plan, and Response. We selected 12 applicable executions per rule without using their outcomes, yielding 108 paired examples from 77 distinct executions. Changing only the evaluator expression produced 28 decision flips (25.9\%); rule-level rates ranged from 0\% to 75\%, and the two-level bootstrap interval was 8.3--47.2\%. The agent intervention used 108 applicable pairs across the same checks and generated a fresh Response under each expression. The reviewer assessed all 216 Responses under the same case standard without seeing the condition label or paired Response. Here 47 pairs flipped (43.5\%), and alignment increased the pass rate by 38.0 points, with a bootstrap interval of 13.9--64.8 points.

These interventions also showed why an aggregate score is insufficient. Three evaluator rules produced no flips because the changed requirement was not decisive for the selected Responses, so zero flips did not establish alignment. For another rule, both expressions passed 11 of 12 Responses even though one pair flipped in each direction; equal aggregate pass rates therefore concealed different case-level decisions.

\begin{figure}[H]
\centering
\includegraphics[width=\linewidth]{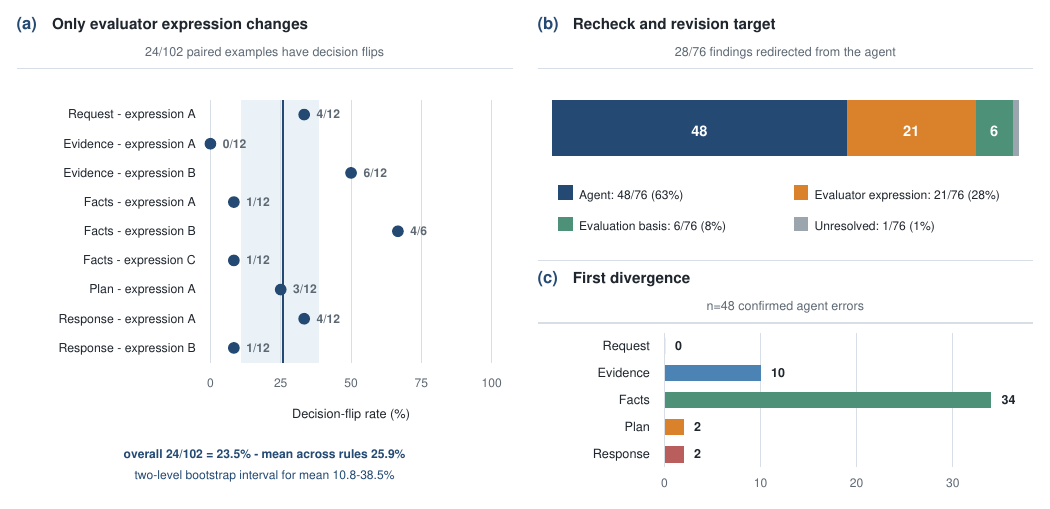}
\caption{Detailed finance results. (a) Decision-flip rates across 102 paired examples for nine tested rules, with the rule mean and 95\% two-level bootstrap interval. (b) Revision targets for 76 initial findings after recheck. (c) First divergence among 48 confirmed agent errors. Statements from the same summary are dependent, and the selected pairs and findings do not estimate prevalence across incoming Requests.}
\label{fig:finance}
\end{figure}

In finance, we selected applicable statements without using outcomes, producing 102 paired examples from 68 statements across nine rules; eight rules contributed 12 pairs and one contributed six. Changing only the evaluator expression produced 24 decision flips (23.5\%). The mean of the rule-level rates was 25.9\%, with a two-level bootstrap interval of 10.8--38.5\%. Figure~\ref{fig:finance}(a) reports the rule-level pattern; statements drawn from the same summary remain dependent.

\paragraph{\rev{Evaluator variability under fixed inputs.}}
\rev{Two measurements quantify the finance noise floor behind the reported flips. First, all 18 rule--condition packets were independently re-scored with every input unchanged: 192 of 204 case--condition decisions agreed (94.1\%), giving a same-input disagreement rate of 5.9\% (95\% Wilson interval 3.4--10.0\%) against the 23.5\% decision-flip rate observed when only the evaluator expression changed. Under a noise-only null at 5.9\%, the probability of at least 24 flips among 102 pairs is below $10^{-8}$; substituting the re-scored labels changed the flip count only from 24 to 28 (23.5\% to 27.5\%). The flip directions also follow the interventions rather than noise: strengthened expressions produced only pass-to-fail flips and weakened expressions only fail-to-pass flips, whereas same-input disagreement is direction-symmetric. Second, 32 repeated runs of the deployed finance evaluator on one fixed input (49 statements) flipped the binary decision for 22 statements at least once, with a median modal-verdict share of 84.4\% across runs. Single-run evaluator decisions are therefore treated as provisional, which is why recheck verifies the standard before attribution.}

\subsection{Recheck and attribution}
\label{app:recheck}

The independent reviewer in each domain rechecked every initial finding and the matched no-finding set shown in the common setup. The reviewer used the Request, agent Response, governing rules, and authoritative Evidence, with summary context also available in finance. The initial finding and higher-budget output remained withheld until the reviewer fixed the disposition and verified the evaluation basis.

Healthcare recheck attributed 16 of 28 findings to the agent and 12 to the evaluator expression; all 26 matched no-findings passed. Finance recheck attributed 48 of 76 findings to the agent, 21 to the evaluator expression, and six to the evaluation basis, while one remained unresolved. Among 18 matched finance no-findings, 15 passed and three contained violations. These results identify the revision target among reviewed findings; they do not estimate an overall agent-error rate.

Among initial findings, agreement with the independent reviewer's disposition increased from 57.1\% to 89.3\% for the healthcare candidate comparison and from 63.2\% to 90.8\% for the finance higher-budget evaluator. The paired gains were 32.1 points (95\% finding-level bootstrap interval 14.3--50.0) and 27.6 points (15.8--39.5). Broader Evidence, more reasoning time, greater retrieval budget, or more evaluation time varied together, so the difference cannot be attributed to alignment alone.

\subsection{First divergence, replication, and evidence boundaries}
\label{app:first-divergence}

Among 16 confirmed healthcare agent errors, the first divergence occurred at Request in five cases and Evidence in 11. Among 48 finance errors, it occurred at Evidence in ten, Facts in 34, Plan in two, and Response in two. We used Evidence when the available sources did not address the subject of the Response; when a relevant source was available but the derived statement went beyond it, we used Facts.

A second model-assisted pass applied the same protocol to the finance records, bases, and rules. It agreed on 94.1\% of condition-level alignment decisions and 88.2\% of decision-flip classifications, 89.5\% of recheck dispositions and 86.8\% of attribution targets, and 93.8\% of first-divergence judgments. The independent reviewer's results remain the reported results; this pass examines reproducibility under the protocol rather than agreement between human reviewers.

The paired examples were selected where the tested rule applied and therefore do not estimate prevalence across incoming Requests; reviewing all findings but only matched no-findings likewise supports attribution among findings rather than an overall error rate. Statements from the same finance summary are dependent, one independent reviewer supplied the decisions in each domain, and some intermediate execution-record information was unavailable. We also observed evaluator variability under fixed inputs, while the higher-budget comparisons changed several resources at once. These boundaries limit population and causal interpretations beyond the controlled one-expression interventions.

\section{Limitations and Broader Impact}
\label{app:limitations}

The empirical evidence uses selected examples rather than a prevalence sample, one independent reviewer per domain, and higher-budget comparisons that vary several resources at once. Some execution records are incomplete, and confidential source data prevents case-level release. These choices limit estimates of overall error rates, inter-reviewer agreement, and the cause of the higher-budget agreement differences.

The framework adds maintenance work and is less suited to settings governed mainly by subjective preference. Evidence from question-answering and document-generation agents may not transfer to other settings, and differently worded expressions can require review by the rule owner. The approach also presumes authoritative Evidence and a legitimate rule owner; it cannot resolve a domain dispute that remains unsettled. Incomplete or strategically generated execution records may require independent logs and source access. Most importantly, alignment can propagate an incorrect or harmful governing rule, so governance of the rule remains prior to attribution.

The framework may help avoid revising an agent when the evaluation basis or a role-specific expression is at fault, especially where rules change over time. However, it may also propagate discriminatory rules, centralize authority, or retain sensitive Requests and Evidence. Relevant safeguards include minimizing and de-identifying retained information, restricting execution-record access, preserving unresolved findings, and auditing governing rules separately from alignment across roles.

\section*{NeurIPS Paper Checklist}

\begin{enumerate}

\item {\bf Claims}
    \item[] Question: Do the main claims made in the abstract and introduction accurately reflect the paper's contributions and scope?
    \item[] Answer: \answerYes{}
    \item[] Justification: The abstract and Section~\ref{sec:intro} state the framework and its bounded empirical claims; Sections~\ref{sec:empirical} and~\ref{sec:conclusion} distinguish controlled results, observational findings, and remaining limits.

\item {\bf Limitations}
    \item[] Question: Does the paper discuss the limitations of the work performed by the authors?
    \item[] Answer: \answerYes{}
    \item[] Justification: Section~\ref{sec:conclusion} summarizes the principal evidence boundary, and Appendix~\ref{app:limitations} discusses transfer, subjectivity, incomplete records, rule ownership, privacy, and harmful governing rules.

\item {\bf Theory assumptions and proofs}
    \item[] Question: For each theoretical result, does the paper provide the full set of assumptions and a complete (and correct) proof?
    \item[] Answer: \answerNA{}
    \item[] Justification: The paper gives formal definitions and attribution conditions in Appendix~\ref{app:formal}, but makes no theorem or proof claim.

    \item {\bf Experimental result reproducibility}
    \item[] Question: Does the paper fully disclose all the information needed to reproduce the main experimental results of the paper to the extent that it affects the main claims and/or conclusions of the paper (regardless of whether the code and data are provided or not)?
    \item[] Answer: \answerYes{}
    \item[] Justification: The framework is the paper's primary contribution, and Sections~\ref{sec:governing-rules}--\ref{sec:evaluation} with Appendices~\ref{app:formal}--\ref{app:templates} specify its governing-rule representation, role-specific expressions, execution record, evaluation basis, checks, and attribution procedure sufficiently to implement it. Section~\ref{sec:empirical} and Appendix~\ref{app:experiment} disclose evaluation-set selection, model components, interventions, review procedures, and statistical analysis; confidential records limit exact case-by-case replication of the two evaluation sets, but not reproduction of the framework.

\item {\bf Open access to data and code}
    \item[] Question: Does the paper provide open access to the data and code, with sufficient instructions to faithfully reproduce the main experimental results, as described in supplemental material?
    \item[] Answer: \answerNo{}
    \item[] Justification: The submission does not release the confidential healthcare records or the agent and evaluator code. Appendix~\ref{app:experiment} instead reports the selection, review protocol, uncertainty calculations, and aggregated results that can be disclosed without identifying the source systems.

\item {\bf Experimental setting/details}
    \item[] Question: Does the paper specify all the training and test details (e.g., data splits, hyperparameters, how they were chosen, type of optimizer) necessary to understand the results?
    \item[] Answer: \answerYes{}
    \item[] Justification: No model is trained. Section~\ref{sec:empirical} defines the evaluated executions and statements, while Appendix~\ref{app:experiment} identifies \texttt{gpt-oss-120b} and \texttt{intfloat/e5-large-v2} and gives evaluation-set selection, intervention conditions, reviewer inputs, uncertainty calculations, and the model-assisted replication results and their limits.

\item {\bf Experiment statistical significance}
    \item[] Question: Does the paper report error bars suitably and correctly defined or other appropriate information about the statistical significance of the experiments?
    \item[] Answer: \answerYes{}
    \item[] Justification: Section~\ref{sec:empirical} reports the controlled-intervention results. Appendix~\ref{app:experiment}, particularly Section~\ref{app:alignment}, states the fixed number of bootstrap replicates, two resampling levels, intervals, interpretation, and why the intervals do not estimate prevalence across incoming Requests.

\item {\bf Experiments compute resources}
    \item[] Question: For each experiment, does the paper provide sufficient information on the computer resources (type of compute workers, memory, time of execution) needed to reproduce the experiments?
    \item[] Answer: \answerNo{}
    \item[] Justification: The paper identifies the model components and experimental design but does not report provider hardware, memory, total runtime, or complete token and cost telemetry. These records were not available consistently across the two evaluations.
    
\item {\bf Code of ethics}
    \item[] Question: Does the research conducted in the paper conform, in every respect, with the NeurIPS Code of Ethics \url{https://neurips.cc/public/EthicsGuidelines}?
    \item[] Answer: \answerYes{}
    \item[] Justification: The study reports anonymized and aggregate evaluation results, withholds identifying confidential material, limits its claims to the evidence obtained, and describes the independent human-review procedure and its limitations.

\item {\bf Broader impacts}
    \item[] Question: Does the paper discuss both potential positive societal impacts and negative societal impacts of the work performed?
    \item[] Answer: \answerYes{}
    \item[] Justification: Appendix~\ref{app:limitations} discusses potential reductions in invalid evaluation alongside risks from harmful rules, concentrated authority, and sensitive execution records, and it identifies practical safeguards.
    
\item {\bf Safeguards}
    \item[] Question: Does the paper describe safeguards that have been put in place for responsible release of data or models that have a high risk for misuse (e.g., pre-trained language models, image generators, or scraped datasets)?
    \item[] Answer: \answerNA{}
    \item[] Justification: The paper does not release a model, confidential dataset, or other asset with a high risk of misuse.

\item {\bf Licenses for existing assets}
    \item[] Question: Are the creators or original owners of assets (e.g., code, data, models), used in the paper, properly credited and are the license and terms of use explicitly mentioned and properly respected?
    \item[] Answer: \answerNo{}
    \item[] Justification: Appendix~\ref{app:experiment} and Refs.~[36--37] identify the E5 retriever and \texttt{gpt-oss-120b}, released under the MIT and Apache 2.0 licenses, respectively. The confidential settings use additional source systems whose service terms cannot be enumerated in the anonymous paper.

\item {\bf New assets}
    \item[] Question: Are new assets introduced in the paper well documented and is the documentation provided alongside the assets?
    \item[] Answer: \answerNA{}
    \item[] Justification: The paper does not release a new dataset, model, or code asset.

\item {\bf Crowdsourcing and research with human subjects}
    \item[] Question: For crowdsourcing experiments and research with human subjects, does the paper include the full text of instructions given to participants and screenshots, if applicable, as well as details about compensation (if any)? 
    \item[] Answer: \answerNA{}
    \item[] Justification: The study does not use crowdsourcing or study participant behavior. One independent reviewer in each domain applies the fixed procedure described in Section~\ref{sec:empirical} and Appendix~\ref{app:experiment}; the analysis concerns the agent executions rather than personal data or outcomes of the reviewers.

\item {\bf Institutional review board (IRB) approvals or equivalent for research with human subjects}
    \item[] Question: Does the paper describe potential risks incurred by study participants, whether such risks were disclosed to the subjects, and whether Institutional Review Board (IRB) approvals (or an equivalent approval/review based on the requirements of your country or institution) were obtained?
    \item[] Answer: \answerNA{}
    \item[] Justification: The reported analysis uses anonymized system executions and expert evaluation rather than an intervention on or analysis of human participants.

\item {\bf Declaration of LLM usage}
    \item[] Question: Does the paper describe the usage of LLMs if it is an important, original, or non-standard component of the core methods in this research? Note that if the LLM is used only for writing, editing, or formatting purposes and does \emph{not} impact the core methodology, scientific rigor, or originality of the research, declaration is not required.
    \item[] Answer: \answerYes{}
    \item[] Justification: Section~\ref{sec:empirical} describes how LLM-assisted outputs enter the healthcare and finance comparisons. Appendix~\ref{app:experiment} identifies \texttt{gpt-oss-120b} and describes the healthcare higher-budget agent and candidate Response, finance higher-budget evaluator, agent-expression intervention, review procedure, and model-assisted replication, together with their limits.

\end{enumerate}

\end{document}